\pdfoutput=1
\def\withauthors{} % arXiv preprint: show authors
\documentclass[conference]{IEEEtran}
\IEEEoverridecommandlockouts
\usepackage{cite}
\usepackage{amsmath}
\usepackage{newtxtext,newtxmath} % Times text and math, as IEEE requires
\usepackage{graphicx}
\usepackage{textcomp}
\usepackage{xcolor}
\usepackage{booktabs}
\usepackage{url}
\usepackage[hidelinks]{hyperref} % clickable URLs, no coloured boxes
\def\BibTeX{{\rm B\kern-.05em{\sc i\kern-.025em b}\kern-.08em
    T\kern-.1667em\lower.7ex\hbox{E}\kern-.125emX}}
\begin{document}

\title{Where the Weights Are: Embedding-Aware Pruning, Distillation, and Quantization of BiLSTM Sentiment Classifiers for CPU Deployment}

\ifdefined\withauthors
\author{
\IEEEauthorblockN{Dharmendra Singh Chaudhary\textsuperscript{*}, Bipin Kumar Marasini\textsuperscript{*}, Kohinoor Dallakoti,\\
Ramesh Kathayat, and Binod Sapkota\textsuperscript{\dag}}
\IEEEauthorblockA{Dept. of Electronics and Computer Engineering, Thapathali Campus\\
Institute of Engineering, Tribhuvan University, Kathmandu, Nepal\\
$\{$dharmendra.078bct016, bipin.078bct014, kohinoor.078bct020, ramesh.078bct034$\}$@tcioe.edu.np\\
bsapkota@tcioe.edu.np}
}
\else
\author{}
\fi

\maketitle

\ifdefined\withauthors
{\renewcommand{\thefootnote}{}\footnotetext{\textsuperscript{*}Dharmendra Singh Chaudhary and Bipin Kumar Marasini contributed equally to this work and are joint first authors.\newline \textsuperscript{\dag}Professor, Dept. of Electronics and Computer Engineering, Thapathali Campus.}}
\fi

\begin{abstract}
Deep learning models perform well across many tasks, but they are computationally heavy and memory-hungry, which makes them difficult to deploy on edge devices such as phones and embedded boards. Model compression aims to make these models smaller and faster while keeping nearly the same accuracy, through pruning, knowledge distillation, and quantization. However, these techniques are usually evaluated in isolation and judged by proxies such as sparsity rather than by the file size and latency that deployment depends on. In this paper, we build a complete compression pipeline and evaluate it end to end, using sentiment analysis as the test case: a BiLSTM classifier with 1.45 million parameters, 88 percent of them in a word-embedding table, trained on two million Amazon reviews. Under one controlled protocol, we compare lottery-ticket pruning, five embedding-compression strategies, three distillation objectives, and four INT8 quantization paths. Pruning 97 percent of the recurrent and dense weights costs only 0.27 accuracy points but does not shrink the stored model, whereas reducing the vocabulary cuts model size 3.4 times for 0.14 points. Combined, the two cost almost double the sum of their individual costs, and distillation recovers only part of the loss. We also make bidirectional LSTMs exportable to ONNX, giving INT8 inference 3.6 times faster than PyTorch's own INT8. Finally, the simplest pipeline, vocabulary reduction followed by INT8 quantization, outperforms the full pipeline, producing a model 4.7 times smaller with nearly equal accuracy (94.14 versus 94.33 percent) and 0.90 ms latency on a single CPU thread.
\end{abstract}


% =====================================================================
\section{Introduction}
% =====================================================================
Deploying text classifiers on CPUs and edge devices requires reducing three costs at once: parameter count, on-disk footprint, and inference latency. Magnitude pruning under the Lottery Ticket Hypothesis (LTH) \cite{frankle2019lottery,frankle2020linear}, knowledge distillation (KD) \cite{hinton2015distilling,romero2015fitnets}, and INT8 quantization \cite{jacob2018quantization} each address part of this problem and are well studied in isolation, mostly on convolutional and Transformer models whose parameters are spread across many similar layers. Much less attention is paid to a simpler question that determines which technique can help at all: \emph{where are the parameters of the model being compressed?}

For classifiers built on a learned token embedding, the answer is often uncomfortable for pruning-first pipelines. A vocabulary of $V{=}20{,}000$ tokens with dimension $d{=}64$ already holds 1.28M parameters before a single recurrent weight is counted. Pruning the recurrent and dense layers, the usual LTH target, can then drive sparsity arbitrarily high on a small fraction of the model while its dominant cost is untouched; and because standard checkpoint formats store pruned weights as dense tensors, high nominal sparsity does not shrink the file at all. Pruning surveys have already observed that reported compression is often not what is measured on disk or at run time \cite{blalock2020state,hoefler2021sparsity}; we show a concrete, architecture-driven instance of this gap and quantify how large it is.

We run one controlled pipeline (Fig.~\ref{fig:system}) that applies pruning, embedding compression, distillation, and quantization to the same BiLSTM classifier, data split, and evaluation protocol, so that their costs and benefits can be compared directly and also \emph{combined}. Our contributions are:
\begin{itemize}
\item \textbf{A parameter-budget analysis} showing that unstructured pruning of a 1.45M-parameter BiLSTM to 97\% sparsity is almost free in accuracy ($-$0.27 points) but cannot shrink the model, because pruning targets only 12\% of the parameters (Section~\ref{sec:res-prune}).
\item \textbf{A controlled comparison of five embedding-compression strategies}, identifying vocabulary reduction and post-training INT8 embedding quantization as the accuracy--size Pareto frontier (Section~\ref{sec:res-emb}).
\item \textbf{Evidence that compression stages do not compose additively}: pruning and vocabulary reduction together cost 0.79 points versus 0.41 expected from their solo costs, and KD recovers only part of the gap (Section~\ref{sec:res-int}).
\item \textbf{A working ONNX deployment path for packed bidirectional LSTMs}, using an exactly equivalent PackedSequence-free reformulation, that runs 3.6$\times$ faster than PyTorch dynamic INT8 at nearly the same size (Section~\ref{sec:res-quant}).
\item \textbf{An end-to-end control experiment} showing that vocabulary reduction plus INT8 quantization alone beats the full prune, distill, and quantize pipeline on accuracy, size, and latency, and the practical guidelines that follow (Section~\ref{sec:res-e2e}).
\end{itemize}

% =====================================================================
\section{Related Work}
% =====================================================================
\paragraph*{Pruning}
Frankle and Carbin \cite{frankle2019lottery} showed that iterative magnitude pruning (IMP) with weight rewinding uncovers sparse ``winning tickets'' that train to full accuracy; later work found that rewinding to an early iteration rather than initialization stabilizes this on harder tasks \cite{frankle2020linear}, and that learning-rate rewinding matches or exceeds weight rewinding \cite{renda2020comparing}. For recurrent models, Narang et al.\ \cite{narang2017exploring} pruned RNNs to roughly 90\% sparsity, and Wen et al.\ \cite{wen2018learning} showed that structured LSTM pruning must remove hidden units consistently across all gates and both weight matrices, which is relevant to the structured-pruning collapse we observe. For language models, movement pruning \cite{sanh2020movement} and one-shot methods such as SparseGPT \cite{frantar2023sparsegpt} prune Transformer weights, but in all of these the embedding matrix is usually excluded or reported separately. Blalock et al.\ \cite{blalock2020state} and Hoefler et al.\ \cite{hoefler2021sparsity} note that sparsity is often reported without the storage format or hardware needed to realize savings; our study measures this effect directly.

\paragraph*{Knowledge distillation}
Soft-label KD \cite{hinton2015distilling} matches a temperature-softened teacher output; FitNets \cite{romero2015fitnets} additionally matches intermediate features; and attention-based feature distillation (AFD) \cite{ji2021show} learns which teacher--student layer pairs to match. For text, BERT has been distilled into BiLSTMs \cite{tang2019distilling} and into smaller Transformers \cite{sanh2019distilbert,jiao2020tinybert}. These works distill into a dense student; we distill into a student that is both heavily pruned and uses a different vocabulary from its teacher, which changes what feature matching can do.

\paragraph*{Quantization}
Jacob et al.\ \cite{jacob2018quantization} formalized affine INT8 quantization and quantization-aware training (QAT); Gholami et al.\ \cite{gholami2022survey} survey the space. INT8 has been applied to BERT \cite{zafrir2019q8bert} and to large language models \cite{dettmers2022llmint8}. Recurrent networks receive less attention, and as we show, framework support for static and QAT quantization of LSTMs is the binding constraint in practice.

\paragraph*{Embedding compression}
Shu and Nakayama \cite{shu2018compressing} compress word embeddings by up to 98\% with compositional codes; ALBERT \cite{lan2020albert} factorizes the embedding into a low-rank product; and tensor-train embeddings \cite{hrinchuk2020tensorized} compress it further. Deep Compression \cite{han2016deep} and the survey of Cheng et al.\ \cite{cheng2018survey} present pruning, quantization, and compact design as composable stages. We test that composability directly, and find that it holds only partly.

\paragraph*{Gap addressed}
Prior work evaluates these families separately, on different models and data, and rarely reports on-disk size and latency alongside sparsity. To our knowledge, no study compares all four families, together with their combinations and controls, on one embedding-dominated recurrent model with disk-verified sizes and measured CPU latency.

% =====================================================================
\section{Methodology}
\label{sec:method}
% =====================================================================

\begin{figure*}[t]
\centering
\includegraphics[width=\textwidth]{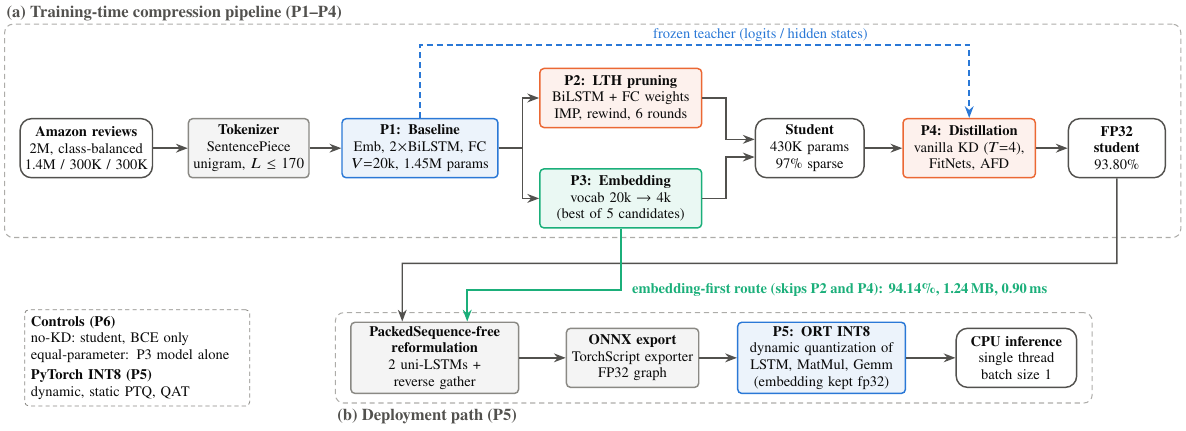}
\caption{System architecture. (a) Training-time pipeline: the Phase~1 baseline is compressed along two disjoint parameter groups, recurrent/dense weights (P2) and the embedding table (P3); their combination is distilled from the frozen baseline (P4). (b) Deployment path (Section~\ref{sec:deploy}): the trained FP32 model is rewritten without PackedSequence (exactly equivalent), exported to ONNX, quantized to INT8 with ONNX Runtime (P5), and run on a single CPU thread. The green path is the embedding-first route (equal-parameter control), which skips pruning and distillation and turns out to be the best configuration (Section~\ref{sec:res-e2e}).}
\label{fig:system}
\end{figure*}

\subsection{System Overview}
Fig.~\ref{fig:system} shows the full system. Phase~1 trains a baseline that also serves as the distillation teacher. Phases~2 and~3 compress disjoint parameter groups: lottery-ticket pruning acts on the BiLSTM and dense weights, and embedding compression acts on the token table. Their winners are combined into one student, which Phase~4 distills from the teacher. Phase~5 quantizes the student to INT8 through PyTorch or, after a reformulation that removes PackedSequence, through ONNX Runtime \cite{onnxruntime}. Phase~6 adds two controls: a \emph{no-KD control} (the student architecture trained with cross-entropy only) and an \emph{equal-parameter control} (the Phase~3 model alone, which has the same 430{,}209 parameters as the student but no pruning mask).

\subsection{Dataset and Preprocessing}
We use a class-balanced binary subsample of the Amazon review corpus \cite{ni2019justifying}: 2{,}000{,}000 reviews, with four- and five-star reviews labeled positive, one- and two-star reviews labeled negative, and three-star reviews removed. The raw pool is 81.9\% positive, so the majority class is undersampled to a 1:1 ratio. Fixed, stratified splits contain 1.4M training, 300K validation, and 300K test reviews. Text is tokenized with a SentencePiece unigram model \cite{kudo2018sentencepiece} (character coverage 0.9995, NFKC normalization) trained on the training split, and sequences are padded or truncated to 170 tokens. At $V{=}20{,}000$ the mean true length is 45.2 tokens and 5.08\% of reviews are truncated.

\subsection{Model Architecture}
\label{sec:arch}
\begin{figure}[t]
\centering
\includegraphics[width=0.94\columnwidth]{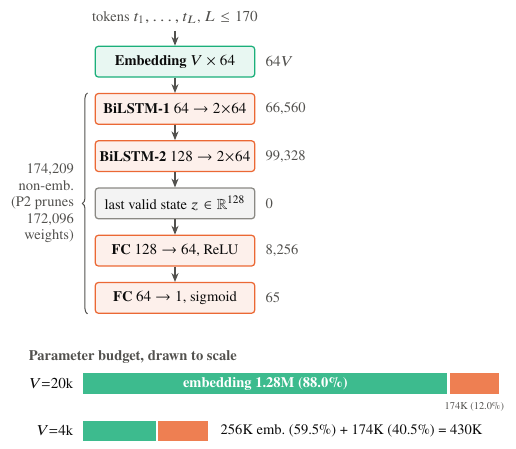}
\caption{BiLSTM classifier with per-layer parameter counts. Orange layers are the Phase~2 pruning target; the green embedding is the Phase~3 target. Bottom: the parameter budget drawn to scale at $V{=}20$k and $V{=}4$k.}
\label{fig:model}
\end{figure}

The classifier (Fig.~\ref{fig:model}) is an embedding $E\in\mathbb{R}^{V\times d}$ ($d{=}64$), two stacked BiLSTM layers \cite{hochreiter1997long} with 64 hidden units per direction, and a two-layer head $128\to64\to1$ with ReLU, dropout 0.3, and a sigmoid output trained with binary cross-entropy $\mathcal{L}_{\mathrm{BCE}}$. Sequences are packed by true length, and the classifier reads the final valid hidden state of each direction, $z_i=[h^{(2),\rightarrow}_{L_i};h^{(2),\leftarrow}_{1}]\in\mathbb{R}^{128}$. The parameter count is
\begin{equation}
N(V)=\underbrace{64V}_{\text{embedding}}+\underbrace{66{,}560+99{,}328}_{\text{BiLSTM 1, 2}}+\underbrace{8{,}321}_{\text{head}},
\label{eq:params}
\end{equation}
so $N(20\text{k})=1{,}454{,}209$, of which 88.0\% is the embedding. All non-embedding layers together hold only 174{,}209 parameters (Fig.~\ref{fig:model}); this single fact bounds what pruning can achieve.

\subsection{Phase 2: Lottery-Ticket Pruning}
Let $\theta$ denote the ten prunable weight matrices (input-to-hidden and hidden-to-hidden weights of both directions of both BiLSTM layers, and the two dense weights; 172{,}096 values) and $\theta^{(0)}$ their values at a fixed initialization. The embedding is excluded, because zeroing individual coordinates of token vectors changes neither the table's shape nor its storage. At round $r$, global magnitude pruning keeps
\begin{equation}
m^{(r)}_k=m^{(r-1)}_k\,\mathbb{1}\big[|\theta_k|>\tau_r\big],\qquad
\theta^{(r)}_k\leftarrow\theta^{(0)}_k\,m^{(r)}_k ,
\label{eq:prune}
\end{equation}
where $\tau_r$ is the $\alpha_r$-quantile of the surviving magnitudes, and survivors are rewound to initialization and retrained. To reach a cumulative sparsity schedule $s_r\in\{50,70,80,90,95,97\}\%$, the per-round fraction is
\begin{equation}
\alpha_r=\frac{s_r-s_{r-1}}{1-s_{r-1}},\qquad s_0=0.
\label{eq:alpha}
\end{equation}
Structured pruning removes whole output rows (hidden units) at $s_r\in\{50,70,90\}\%$. Sparsity is verified by reloading saved tensors and counting zeros, and size is the measured file size. Pruning directly to 97\% in one shot, without replaying the schedule, collapsed accuracy to chance, so every seed replays the full schedule.

\subsection{Phase 3: Embedding Compression}
We compare five candidates against the fp32 baseline table (5.12\,MB): (i)--(ii) vocabulary reduction to 8{,}000 or 4{,}000 tokens with a retrained tokenizer; (iii) ALBERT-style rank-16 factorization $E\approx\tilde{E}W_p$, $\tilde{E}\in\mathbb{R}^{V\times16}$ \cite{lan2020albert}; and (iv)--(v) post-training symmetric INT8 quantization of the table with one scale per tensor or per row:
\begin{equation}
s=\tfrac{\max|W|}{127},\qquad W_q=\mathrm{clamp}\big(\mathrm{round}(W/s),\pm127\big),
\label{eq:quant}
\end{equation}
dequantized as $\hat{W}=sW_q$.

\subsection{Phase 4: Knowledge Distillation}
The student combines the 4{,}000-token embedding with the 97\%-sparse mask transferred from Phase~2; the mask is enforced by a forward hook so pruned weights remain exactly zero. The frozen baseline is the teacher. With student and teacher logits $\ell^S,\ell^T$ and temperature $T{=}4$, vanilla KD \cite{hinton2015distilling} minimizes
\begin{equation}
\mathcal{L}_{\mathrm{KD}}=\lambda T^2\,\mathrm{BCE}\big(\sigma(\ell^S/T),\sigma(\ell^T/T)\big)+(1-\lambda)\,\mathcal{L}_{\mathrm{BCE}},
\label{eq:kd}
\end{equation}
with $\lambda{=}0.5$.
FitNets \cite{romero2015fitnets} adds a hint loss $\|W_h z^S-z^T\|_2^2$ on the pooled features, with a learned $W_h\in\mathbb{R}^{128\times128}$, to $\mathcal{L}_{\mathrm{BCE}}$ (unweighted sum). Because the student and teacher tokenize the same review differently, per-timestep matching would compare unrelated tokens; our AFD variant therefore attends from each student timestep to all teacher timesteps at both BiLSTM layers $\ell$,
\begin{align}
A_\ell&=\mathrm{softmax}\Big((H^S_\ell P^S_\ell)(H^T_\ell P^T_\ell)^{\top}/\sqrt{64}\Big),\label{eq:afd-att}\\
\mathcal{L}_{\mathrm{AFD}}&=\tfrac{\beta}{2}\textstyle\sum_{\ell}\big\|H^S_\ell P^S_\ell-A_\ell H^T_\ell P^T_\ell\big\|^2+(1-\beta)\mathcal{L}_{\mathrm{BCE}},
\label{eq:afd}
\end{align}
where $H_\ell\in\mathbb{R}^{L\times128}$ are the layer-$\ell$ hidden states, $P_\ell\in\mathbb{R}^{128\times64}$ are learned projections, the softmax runs over teacher positions, $\beta{=}0.5$, and padded positions are masked. This is an adaptation of the attention mechanism of \cite{ji2021show} to sequence misalignment, not a reimplementation of its layer-selection meta-network.

\subsection{Phase 5: INT8 Quantization}
We apply three PyTorch INT8 methods to the distilled student, all built on (\ref{eq:quant}): dynamic quantization (weights offline, activation scales computed per batch), static post-training quantization (PTQ; activation ranges calibrated offline), and QAT with fake quantization and the straight-through estimator \cite{jacob2018quantization}. PyTorch's quantizable LSTM, which static PTQ and QAT require, runs a Python loop per timestep and does not accept packed sequences, so QAT is fine-tuned on a 20{,}000-review subset for two epochs.

\subsection{Deployment Path (Fig.~\ref{fig:system}b)}
\label{sec:deploy}
The lower lane of Fig.~\ref{fig:system} turns a trained FP32 checkpoint into an INT8 model that runs on a CPU. It does not change training: it starts from a saved checkpoint and has four steps, from left to right.

\emph{1) PackedSequence-free reformulation.} During training, each BiLSTM reads its batch through \texttt{pack\_padded\_sequence}, which lets each direction process only the real tokens of each review. Neither PyTorch ONNX exporter can trace the resulting \texttt{PackedSequence}, so the trained model cannot be exported as is. We therefore rewrite each BiLSTM layer as two unidirectional LSTMs whose weights are copied unchanged from the trained layer. The forward LSTM reads the padded sequence directly; padding comes after the real tokens and the classifier reads the state at the last real token, so the padded steps cannot affect the output. The backward LSTM must start at each review's last real token, not at the end of the padding. A per-row index gather therefore reverses only the first $L_i$ positions of row $i$ before the backward LSTM, and the same index maps its outputs back to their original positions for the next layer. Padding never enters the backward recurrence. The rewritten model matches the packed model to within $10^{-6}$ maximum logit difference, so the rewrite changes the graph's structure but not what it computes.

\emph{2) ONNX export.} The rewritten FP32 model is exported to an ONNX graph with PyTorch's TorchScript exporter, with inputs padded to the fixed length of 170 tokens. The graph contains only standard operators (\texttt{Gather} for the embedding lookup, \texttt{LSTM}, \texttt{MatMul}, and \texttt{Gemm}) and no PyTorch-specific code, so it can run without PyTorch installed.

\emph{3) ONNX Runtime INT8 (P5).} We apply ONNX Runtime's dynamic quantization \cite{onnxruntime} to the \texttt{LSTM}, \texttt{MatMul}, and \texttt{Gemm} operators. Their weights are stored as INT8 using (\ref{eq:quant}), and activation scales are computed at run time from each input, so no calibration data is needed. The embedding (\texttt{Gather}) stays in fp32 by default; Section~\ref{sec:res-e2e} also reports a variant in which it is quantized.

\emph{4) CPU inference.} The quantized graph is run by ONNX Runtime on one CPU thread with batch size~1, which approximates a single request on a small device. Latency is the mean, p50, and p95 over 300 runs, and accuracy is measured on the full 300K test set.

Two routes enter this lane. The grey arrow brings in the full-pipeline student (pruned, 4k vocabulary, distilled). The green arrow brings in the Phase~3 model directly, skipping pruning and distillation; this is the equal-parameter control, and it gives the best result in the study (94.14\%, 1.24\,MB, 0.90\,ms; Section~\ref{sec:res-e2e}). The dashed box at the lower left lists what is evaluated outside this lane for comparison: the Phase~6 controls and the three PyTorch INT8 methods described above.

\subsection{Experimental Setup}
All runs use one machine (AMD Ryzen~7 6800HS, 16\,GB RAM, NVIDIA RTX~3050 4\,GB) and PyTorch \cite{paszke2019pytorch}. Training uses Adam \cite{kingma2015adam} (learning rate $10^{-3}$, batch 1024, no weight decay or gradient clipping) with early stopping on validation loss (patience 3); KD runs use the same criterion with a 20-epoch cap. Final configurations are trained with three seeds (42, 13, 1337) and reported as mean $\pm$ standard deviation; exploratory sweeps use seed 42, and every caption states which applies. We report test accuracy, F1, ROC-AUC, measured file size, and single-thread CPU latency at batch size 1 (mean, p50, p95 over 300 runs).

% =====================================================================
\section{Results and Discussion}
% =====================================================================

\subsection{Baseline}
The baseline reaches 94.33 $\pm$ 0.03\% accuracy, 94.31 $\pm$ 0.05\% F1, and 98.58 $\pm$ 0.01\% ROC-AUC over three seeds, at 5.82\,MB on disk, and trains in 545\,s (8--9 epochs). These are the reference numbers for every cost reported below.

\subsection{Pruning: Sparsity Is Not a Size Metric}
\label{sec:res-prune}
\begin{figure}[t]
\centering
\includegraphics[width=\columnwidth]{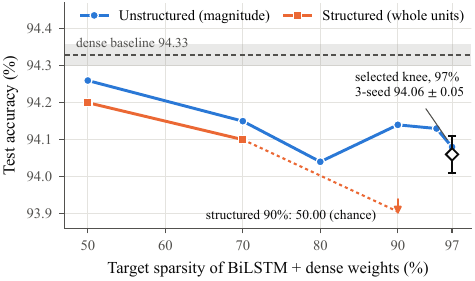}
\caption{Accuracy versus sparsity of the BiLSTM and dense weights (embedding untouched); single-seed sweep, with the three-seed mean at the selected 97\% knee. The shaded band is the baseline mean $\pm$ std. Structured pruning at 90\% falls off the axis to chance accuracy.}
\label{fig:prune}
\end{figure}

Unstructured pruning is very tolerant (Fig.~\ref{fig:prune}): accuracy stays between 94.04\% and 94.26\% over the whole 50--97\% sweep, and the 97\% knee costs only 0.27 points (94.06 $\pm$ 0.05\%, three seeds). Structured pruning holds at 50\% and 70\% but collapses to exactly chance (50.00\%) at 90\%. Since we did not test sparsities between 70\% and 90\%, the collapse point is only bracketed; the exact-chance outcome is consistent with whole gates being removed without the gate-consistent grouping of \cite{wen2018learning}.

Accuracy is not the problem; size is. Pruning targets 172{,}096 of 1{,}454{,}209 parameters (11.8\%), so even a perfect sparse format could only shrink the model from 5.82\,MB toward the 5.12\,MB embedding, a 12\% ceiling. With dense tensors, a finalized pruned checkpoint is exactly baseline size (5.82\,MB). Our saved checkpoint was in fact \emph{larger} (7.18\,MB, +23\%) because the pruning mask was serialized next to the unfinalized weights. This is an avoidable implementation choice, but an easy one to miss when sparsity is the only metric reported. \textbf{Takeaway:} for embedding-dominated models, sparsity percentages overstate compression, and file size should be measured, not inferred.

\subsection{Embedding Compression: The Dominant Lever}
\label{sec:res-emb}
\begin{figure}[t]
\centering
\includegraphics[width=\columnwidth]{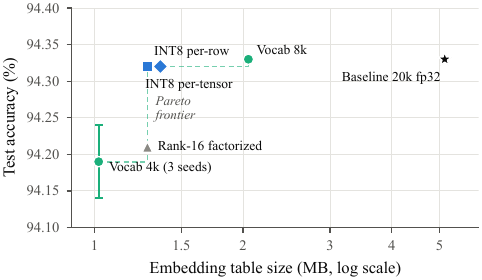}
\caption{Accuracy versus embedding table size for the five candidates (Table~\ref{tab:emb}). The dashed line is the Pareto frontier; the error bar is the three-seed std of Vocab 4k.}
\label{fig:emb}
\end{figure}

Table~\ref{tab:emb} and Fig.~\ref{fig:emb} compare the five candidates. The Pareto frontier is vocabulary 8k $\to$ INT8 per-tensor $\to$ vocabulary 4k. Rank-16 factorization and per-row INT8 are dominated by per-tensor INT8, which matches their size and beats their accuracy without any retraining. Vocabulary 4k gives the largest reduction, 5$\times$ on the table and 3.4$\times$ on the whole model (5.82 to 1.73\,MB), for 0.14 points.

\paragraph*{Outcome of Table~\ref{tab:emb}}
The main outcome is that the embedding, unlike the recurrent weights, can be compressed with almost no loss of accuracy. Every candidate shrinks the 5.12\,MB table by 2.5--5$\times$, removing 3.1--4.1\,MB, and every candidate stays within 0.14 points of the baseline (94.19--94.33\%). The 97\% pruning of Section~\ref{sec:res-prune} removed no bytes from the stored model. Because accuracy hardly varies, the choice among candidates depends on size and on whether retraining is needed. Row by row: (i) Vocabulary 8k loses no accuracy at 2.5$\times$. (ii) Per-tensor INT8 reaches 4$\times$ for 0.01 points and needs no retraining, which makes it the cheapest option to apply. (iii) Per-row INT8 has the same accuracy as per-tensor but is slightly larger, because it stores one scale per token (0.08\,MB), so per-row scaling brings no benefit here. (iv) Rank-16 factorization also reaches 4$\times$ but loses 0.12 points and requires retraining. (v) Vocabulary 4k gives the most compression, 5$\times$, for 0.14 points. Vocabulary reduction and INT8 change different things (the number of rows and the bits per value), so they can be combined.

\begin{table}[t]
\caption{Embedding compression candidates (seed 42, except Baseline and Vocab 4k: three-seed means)}
\label{tab:emb}
\centering
\begin{tabular}{@{}lccc@{}}
\toprule
Candidate & Table size & Ratio & Accuracy (\%) \\
\midrule
Baseline (20k, fp32) & 5.12\,MB & 1.0$\times$ & 94.33 \\
Vocab 8k & 2.05\,MB & 2.5$\times$ & 94.33 \\
\textbf{Vocab 4k (selected)} & \textbf{1.02\,MB} & \textbf{5.0$\times$} & \textbf{94.19 $\pm$ 0.05} \\
Rank-16 factorization & 1.28\,MB & 4.0$\times$ & 94.21 \\
INT8 PTQ, per-tensor & 1.28\,MB & 4.0$\times$ & 94.32 \\
INT8 PTQ, per-row & 1.36\,MB & 3.8$\times$ & 94.32 \\
\bottomrule
\end{tabular}
\end{table}

We select vocabulary reduction for the student because it is the most aggressive frontier point and because it keeps the study's compression axes separate: vocabulary in Phase~3, sparsity in Phase~2, and numeric precision in Phase~5. Reducing $V$ does not change any matrix dimension downstream of the lookup, so this choice compresses storage, not compute. The two levers are also complementary: Section~\ref{sec:res-e2e} applies INT8 to the reduced table as well.

\subsection{Distillation: Simpler Objectives Suffice}
Table~\ref{tab:kd} compares the three objectives on the identical pruned, 4k-vocabulary student. Vanilla KD is best in the single-seed sweep; over three seeds it reaches 93.83 $\pm$ 0.10\% and FitNets 93.70 $\pm$ 0.03\%, a 0.13-point gap within seed noise. AFD trails by 5.24 points and is early-stopped at epoch 4 (patience 3), converging quickly to a much worse optimum. AFD computes its attention map from the student's own hidden states, which a 97\%-sparse recurrence has already degraded, so the objective may be matching noise. We ran AFD with one untuned configuration ($\beta{=}0.5$, learning rate $10^{-3}$), so this is evidence about our sequence-attention variant at this compression level, not about attention-based distillation in general.

\begin{table}[t]
\caption{Distillation objectives on the same pruned, 4k-vocabulary student}
\label{tab:kd}
\centering
\setlength{\tabcolsep}{4pt}
\begin{tabular}{@{}lcccc@{}}
\toprule
 & \multicolumn{3}{c}{Seed 42} & 3 seeds \\
\cmidrule(lr){2-4}\cmidrule(l){5-5}
Objective & Acc.\,(\%) & F1\,(\%) & Epochs & Acc.\,(\%) \\
\midrule
\textbf{Vanilla KD} & \textbf{93.96} & \textbf{93.92} & 20 & \textbf{93.83 $\pm$ 0.10} \\
FitNets & 93.74 & 93.70 & 20 & 93.70 $\pm$ 0.03 \\
AFD (ours, adapted) & 88.72 & 88.29 & 4 & --- \\
\bottomrule
\end{tabular}
\end{table}

\subsection{Compression Stages Do Not Compose Additively}
\label{sec:res-int}
\begin{figure}[t]
\centering
\includegraphics[width=\columnwidth]{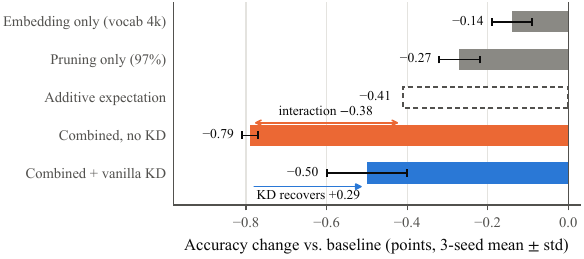}
\caption{Accuracy change relative to the baseline (three-seed means $\pm$ std). The combined architecture is 0.38 points worse than the additive expectation; vanilla KD recovers 0.29 points of the 0.79-point cost.}
\label{fig:int}
\end{figure}

If pruning and embedding compression cost accuracy independently, their combination should cost $0.14+0.27=0.41$ points. Trained without a teacher, the combined architecture costs 0.79 points (93.54 $\pm$ 0.02\%, three seeds), almost double (Fig.~\ref{fig:int}). Estimating the interaction term as $\Delta_{\mathrm{int}}=a_{\mathrm{both}}-a_{\mathrm{emb}}-a_{\mathrm{prune}}+a_{\mathrm{base}}$ from the four three-seed means gives $-0.38$ points, with a standard error of 0.05 points propagated from the per-arm standard deviations, so the effect is many times larger than seed noise (with $n{=}3$ per arm, this is indicative rather than a formal test). The mechanism is a change of denominator: the same 97\% mask removes 166{,}933 weights, which is 11.5\% of the 1.45M-parameter baseline but 38.8\% of the 430K-parameter small-vocabulary model. KD recovers 0.29 points, leaving a net cost of 0.50 points (93.83 $\pm$ 0.10\%). \textbf{Takeaway:} a pipeline validated stage by stage can underestimate its combined cost by a factor of two, so the compression stages must be evaluated jointly.

\subsection{Quantization and Deployment}
\label{sec:res-quant}
\begin{figure}[t]
\centering
\includegraphics[width=\columnwidth]{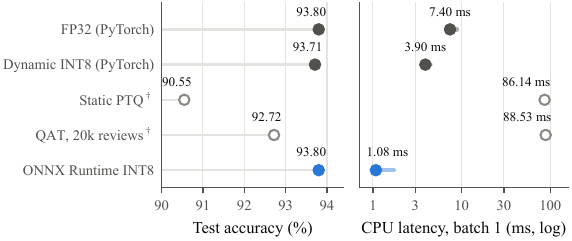}
\caption{Accuracy (left) and CPU latency (right, log scale; dot is the mean, bar spans p50--p95) of the quantization paths in Table~\ref{tab:quant}. Hollow markers ($\dagger$) are confounded by the lack of sequence packing.}
\label{fig:quant}
\end{figure}

Table~\ref{tab:quant} and Fig.~\ref{fig:quant} compare the quantization paths on the distilled student (FP32: 93.80\%, 1.73\,MB). PyTorch dynamic INT8 loses 0.09 points and shrinks the file by 30\%. Static PTQ (90.55\%) and QAT (92.72\%) are both less accurate and about 12$\times$ slower than FP32, because the quantizable LSTM they require runs a Python loop per timestep \emph{and} cannot use packing, so it processes all 170 padded steps instead of only each review's real tokens (45.2 on average at $V{=}20$k). These two causes cannot be separated with our setup, so the static PTQ and QAT rows reflect the PyTorch implementation as much as the quantization method.

\begin{table}[t]
\caption{INT8 quantization of the distilled student (single-thread CPU, batch 1, 300 runs)}
\label{tab:quant}
\centering
\footnotesize
\setlength{\tabcolsep}{3pt}
\begin{tabular}{@{}lccc@{}}
\toprule
 & Acc. & Size & Latency (ms) \\
Method & (\%) & (MB) & mean / p50 / p95 \\
\midrule
FP32 (PyTorch) & 93.80 & 1.73 & 7.40 / 7.13 / 8.86 \\
Dynamic INT8 (PyTorch) & 93.71 & 1.21 & 3.90 / 3.80 / 4.43 \\
Static PTQ$^\dagger$ & 90.55 & 1.28 & 86.14 / 85.68 / 90.62 \\
QAT, 20k reviews$^\dagger$ & 92.72 & 1.28 & 88.53 / 86.76 / 97.34 \\
\textbf{ONNX Runtime INT8} & \textbf{93.80} & \textbf{1.24} & \textbf{1.08 / 1.01 / 1.72} \\
\bottomrule
\multicolumn{4}{@{}p{0.95\columnwidth}@{}}{\footnotesize $^\dagger$Uses PyTorch's quantizable LSTM: per-timestep Python loop, no sequence packing (all 170 steps processed).}
\end{tabular}
\end{table}

With the PackedSequence-free rewrite, ONNX Runtime INT8 matches the FP32 accuracy (93.80\%) at 1.24\,MB and runs in 1.08\,ms, which is 3.6$\times$ faster than PyTorch dynamic INT8 even though it processes all 170 padded timesteps rather than only the real tokens. At hidden size 64 and batch size 1, per-call framework overhead, not recurrent arithmetic, dominates latency, so a compiled runtime matters more than avoiding padded computation.

\subsection{End-to-End: The Full Pipeline Does Not Beat Doing Less}
\label{sec:res-e2e}
\begin{figure}[t]
\centering
\includegraphics[width=\columnwidth]{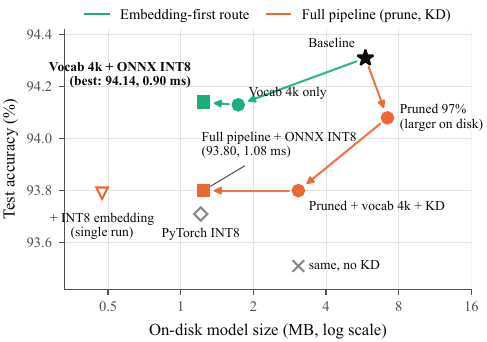}
\caption{Accuracy versus on-disk size (log scale) along the two routes of Fig.~\ref{fig:system}. The embedding-first route (green) reaches higher accuracy than the full pipeline (orange) at the same 1.24\,MB, and with lower latency.}
\label{fig:e2e}
\end{figure}

Table~\ref{tab:e2e} and Fig.~\ref{fig:e2e} follow one checkpoint chain through every stage. The full pipeline (97\% pruning, 4k vocabulary, vanilla KD, ONNX INT8) reduces size 4.7$\times$ (5.82 to 1.24\,MB) for 0.53 points relative to the three-seed baseline. However, the equal-parameter control, which uses the same 4k-vocabulary model without pruning or distillation and goes through the same ONNX INT8 path, reaches \textbf{94.14\%} at the same 1.24\,MB and a lower \textbf{0.90\,ms}: it is better on all three axes. This follows from the earlier results. Pruning buys no storage (Section~\ref{sec:res-prune}), the interaction penalty is real (Section~\ref{sec:res-int}), and distillation repays only part of it, so the full pipeline pays 0.34 points for nothing it can measure. Additionally, quantizing the embedding (adding \texttt{Gather} to the INT8 operators) brings the distilled model to 0.47\,MB (12.3$\times$ smaller) at 93.79\% and 0.92\,ms in a single run, which confirms that the embedding is where the remaining bytes are.

\begin{table}[t]
\caption{End-to-end summary. One checkpoint chain: seed 42 up to Vocab 4k, seed 13 from Distilled onward (seed 42's sweep checkpoint was not saved). ONNX rows are measured on the full 300K test set.}
\label{tab:e2e}
\centering
\footnotesize
\setlength{\tabcolsep}{3pt}
\begin{tabular}{@{}lcccc@{}}
\toprule
 & Acc. & AUC & Size & Latency \\
Stage & (\%) & (\%) & (MB) & (ms) \\
\midrule
Baseline ($V$=20k) & 94.31 & 98.58 & 5.82 & --- \\
Pruned 97\%$^\ddagger$ & 94.08 & 98.45 & 7.18 & --- \\
Vocab 4k only & 94.13 & 98.51 & 1.73 & --- \\
Pruned + 4k + KD$^\ddagger$ & 93.80 & 98.40 & 3.07 & --- \\
\quad + PyTorch dyn.\ INT8 & 93.71 & 98.39 & 1.21 & 3.90 \\
\quad + ONNX INT8 (full pipeline) & 93.80 & 98.39 & 1.24 & 1.08 \\
\quad + ONNX INT8, emb.\ too$^\ast$ & 93.79 & 98.40 & 0.47 & 0.92 \\
Pruned + 4k, no KD$^\ddagger$ & 93.51 & 98.26 & 3.07 & --- \\
\textbf{Vocab 4k + ONNX INT8} & \textbf{94.14} & \textbf{98.51} & \textbf{1.24} & \textbf{0.90} \\
\bottomrule
\multicolumn{5}{@{}p{0.95\columnwidth}@{}}{\footnotesize $^\ddagger$Checkpoint stores unfinalized pruning state; finalized dense size is 5.82\,MB ($V$=20k) or 1.73\,MB ($V$=4k).\newline $^\ast$Single run, not yet repeated across seeds.}
\end{tabular}
\end{table}

\paragraph*{Practical guidelines}
For embedding-dominated text classifiers deployed on CPUs, our results suggest the following order of operations: (1) measure the parameter budget before choosing a technique; (2) compress the embedding first, by reducing the vocabulary or quantizing the table, which needs no retraining; (3) use a compiled INT8 runtime rather than eager-mode quantization of recurrent layers; and (4) add pruning or distillation only if a sparse-aware storage format or a compute-bound target makes their savings measurable, and evaluate them jointly with the other stages.

% =====================================================================
\section{Limitations}
\label{sec:limits}
% =====================================================================
The findings above should be read with the following limitations in mind.

\begin{itemize}
\item \textbf{One model, one dataset, one task.} All results come from a two-layer BiLSTM (hidden size 64) on binary sentiment classification of English Amazon reviews. Our main argument depends on the embedding holding most of the parameters (88\% here). Models in which the embedding is a small share, such as large Transformer encoders, may respond to pruning differently. Whether the findings transfer to Transformers, multi-class or multilingual tasks, or large-vocabulary output layers is a hypothesis we have not tested.
\item \textbf{Hardware and metrics.} We measure on one laptop-class x86 CPU (AMD Ryzen~7 6800HS) as a proxy for edge hardware, not on ARM phones, microcontrollers, or other embedded boards. Latency is measured only at batch size~1 on a single thread. Peak memory and energy are not measured, and file size stands in for memory footprint.
\item \textbf{Statistical strength.} Final configurations use three seeds, so the interaction estimate in Section~\ref{sec:res-int} is indicative rather than a formal significance test. The exploratory sweeps, the Table~\ref{tab:emb} candidates other than the baseline and Vocab 4k, the AFD run, and the embedding-inclusive and equal-parameter ONNX results are single runs. The end-to-end chain in Table~\ref{tab:e2e} combines checkpoints from two seeds.
\item \textbf{Method coverage.} The 97\% pruning mask was found on the 20k-vocabulary model and transferred to the 4k student, not found again for it. Structured pruning was not gate-aware, and its collapse point is only known to lie between 70\% and 90\%. Pruned models were stored in dense formats, so we did not measure what a sparse storage format or sparse kernels could save. AFD was run with a single untuned configuration. QAT was fine-tuned on only a 20k-review subset, so its accuracy is a lower bound. The latency of static PTQ and QAT is confounded by PyTorch's quantizable LSTM, which cannot use sequence packing. Compositional-code \cite{shu2018compressing} and tensor-train \cite{hrinchuk2020tensorized} embeddings were not compared.
\item \textbf{Tooling.} The ONNX path relies on PyTorch's legacy TorchScript exporter. The newer exporter traces our rewrite but triggers a shape-inference error in ONNX Runtime's quantization preprocessing. The exported graph uses a fixed length of 170 tokens, so it does not benefit from short reviews.
\item \textbf{Data provenance.} The exact release version of the review corpus could not be confirmed from provenance metadata, and users of the derived splits should check the original terms of use.
\end{itemize}

% =====================================================================
\section{Conclusion}
% =====================================================================
Where a technique's target sits in the parameter budget determines how much it can achieve. In a BiLSTM sentiment classifier whose embedding holds 88\% of the parameters, pruning the remaining layers to 97\% sparsity is nearly free in accuracy but saves no storage, while reducing the vocabulary delivers most of the achievable compression. Pruning and embedding compression interact, costing almost twice the sum of their individual costs, and distillation recovers only part of the penalty. A PackedSequence-free reformulation makes bidirectional LSTMs exportable to ONNX, where INT8 inference runs 3.6$\times$ faster than PyTorch dynamic quantization. Most importantly for practitioners, vocabulary reduction followed by INT8 quantization beats the full prune, distill, and quantize pipeline on accuracy, size, and latency. More broadly, compression stages should be measured together, and against deployment quantities such as file size and latency rather than proxies such as sparsity. Future work will repeat the embedding-inclusive and control results across seeds, add gate-aware structured pruning and compositional-code embeddings \cite{shu2018compressing}, re-derive pruning masks for the small-vocabulary model, and test whether the findings transfer to Transformer encoders and to GPU throughput targets. \ifdefined\withauthors
Code, trained models, raw metrics, and figure scripts are publicly available at
\begin{center}
\url{https://github.com/Bipin-km/bilstm-sentiment-compression}
\end{center}
\else
Code, metrics, and figure scripts will be released upon acceptance.
\fi

\bibliographystyle{IEEEtran}
\bibliography{refs}

\end{document}